\documentclass[10pt,twocolumn,letterpaper]{article}

\usepackage[pagenumbers]{cvpr}   

\usepackage{booktabs}
\usepackage{array}
\usepackage{pifont}
\usepackage{capt-of}
\usepackage{multirow}
\usepackage{listings}

\newcommand{\cmark}{\ding{51}}
\newcommand{\xmark}{\ding{55}}

\definecolor{cvprblue}{rgb}{0.21,0.49,0.74}
\usepackage[
    pagebackref,
    breaklinks,
    colorlinks,
    allcolors=cvprblue
]{hyperref}

\title{MultiChartNet: Task-Aware Data Generation
for Multi-Panel Chart Understanding}

\author{
Pengyuan Li\textsuperscript{1}\footnotemark \quad
Alexander Skula\textsuperscript{2} \quad
Isaac Sanchez\textsuperscript{1} \quad
Dhiraj Joshi\textsuperscript{1} \\
Jovana Kondic\textsuperscript{2} \quad
Aude Oliva\textsuperscript{2} \quad
Rogerio Feris\textsuperscript{1}
\\[0.5em]
\textsuperscript{1} MIT-IBM Computing Research Lab \qquad
\textsuperscript{2} Massachusetts Institute of Technology 
}

\begin{document}

\twocolumn[{%
\renewcommand\twocolumn[1][]{#1}%
\maketitle
}]

\footnotetext{Corresponding author: \texttt{pengyuan@ibm.com}}

\begin{abstract}

Understanding multi-panel charts requires vision-language
models (VLMs) to integrate information across related views
and perform complex reasoning beyond individual chart
interpretation. However, large-scale, grounded supervision
aligned with cross-panel reasoning tasks remains limited.
We introduce \textbf{MultiChartNet}, a large-scale dataset
for multi-panel chart understanding, constructed from
real-world tables through task-aware semantic view planning.
Rather than generating charts independently, our planner
selects and organizes source-table information into
complementary views according to learning objectives.
These views are rendered into coordinated multi-panel charts
using executable plotting code, while inter-view semantic
relationships and rationales guide QA generation, and
source-cell references enable answer computation and
verification. This framework supports scalable, verifiable
supervision across five task families: reconstruction,
summarization, comparison, compositional reasoning, and
verification. MultiChartNet contains 2.4 million training
examples derived from 292,341 real-world tables, with
automated checks for numerical consistency and visual quality.
Experiments across three VLM families demonstrate that
both task-specific and joint training improve chart
understanding, particularly cross-panel compositional
reasoning. Compact models trained on MultiChartNet
outperform substantially larger open-weight models on
our test set and show promising transfer to public
chart benchmarks. The dataset will be publicly available
to the research community at \url{https://huggingface.co/datasets/ibm-granite/ChartNet/viewer/multichart}.

\end{abstract}

\begin{figure*}[t]
\centering
\includegraphics[width=\textwidth]{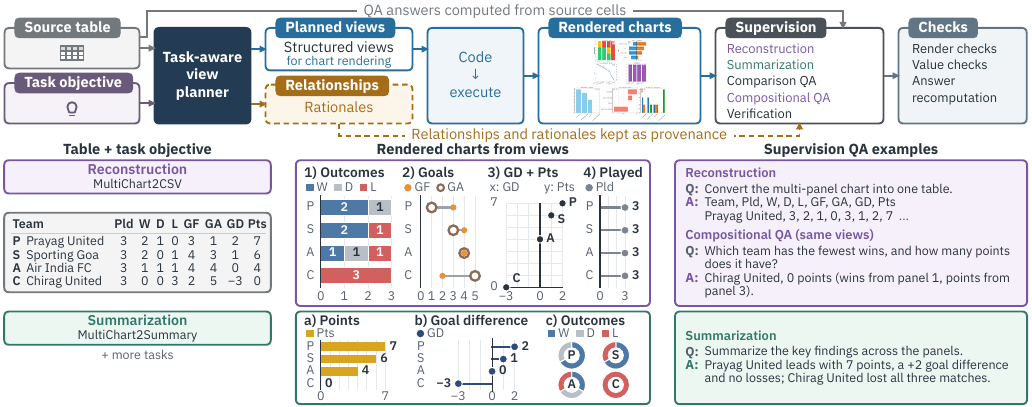}
\caption{MultiChartNet data-generation pipeline. Top: Given a source table and a task objective, the task-aware planner organizes the data into complementary views that are rendered with executable plotting code. Source-cell references let QA answers be computed and verified, and inter-view relationships and rationales are kept as provenance. Bottom: One source table yields different multi-panel charts and grounded supervision for reconstruction (MultiChart2CSV), summarization (MultiChart2Summary), and compositional QA.}
\label{fig:approach}
\end{figure*}

\section{Introduction}
\label{sec:intro}

Scientific figures, financial reports, and analytical dashboards often distribute complex information across multiple related charts or panels. Understanding these visualizations requires vision-language models (VLMs) to integrate evidence across views, align shared entities and quantities, and perform compositional reasoning beyond individual chart interpretation. Despite recent progress, current VLMs still struggle with complex chart understanding, as demonstrated by recent benchmarks on professional chart interpretation and multi-chart reasoning~\cite{garre2026chartography,zhu2025multichartqa}. These limitations highlight the challenge of developing VLMs capable of reliable multi-panel understanding and reasoning.

A key bottleneck in advancing these capabilities is the lack of scalable, grounded supervision for complex chart understanding. Existing efforts, such as ChartQA, CharXiv\cite{wang2024charxiv}, and ChartMuseum\cite{tang2025chartmuseum}, have advanced the field through curated datasets and benchmarks covering diverse real-world charts and reasoning tasks, but their reliance on costly data collection and annotation limits scalability. To overcome the scalability limitations of data collection and annotation, recent approaches such as ChartNet\cite{kondic2026chartnet} and ChartM3\cite{xu2025chartm3} have explored code-guided synthetic data generation to produce large-scale chart supervision. Meanwhile, benchmarks such as MultiChartQA\cite{zhu2025multichartqa} and InterChart\cite{iyengar2025interchart} have highlighted the challenges of reasoning across multiple related charts. However, a gap remains in generating large-scale, task-oriented multi-panel charts data that preserves relationships across views and provides verifiable supervision grounded in real-world tables. Addressing this gap requires not only generating diverse charts, but also selecting and organizing underlying data into complementary views according to specific learning objectives.

To address this gap, we introduce \textbf{MultiChartNet}, a large-scale multimodal dataset constructed through task-aware view planning that transforms real-world tables into coordinated multi-panel charts. Rather than independently generating or combining charts, our view planner determines how information from a shared source table should be selected and organized into complementary views to support different learning objectives. Specifically, reconstruction-oriented planning distributes the source table's numerical content across complementary panels, while summarization-oriented planning selects salient views that highlight patterns and relationships. As illustrated in Figure~\ref{fig:approach}, the same source table can produce different multi-panel representations depending on the planning objective. Together, these mechanisms support scalable, grounded supervision across five task families: \textbf{reconstruction,
summarization, comparison, compositional reasoning, and verification}. The resulting dataset contains 2.4 million training examples derived from 292,341
real-world tables across FinTabNet~\cite{zheng2021gte}, PubTables-1M~\cite{smock2022pubtables}, and WikiTables~\cite{bhagavatula2015tabel}, with automated checks for numerical consistency and visual quality. We further construct a held-out test set to systematically evaluate these capabilities, including tasks that require integrating evidence across multiple panels.

Experiments across three VLM families demonstrate the effectiveness of MultiChartNet for multi-panel chart understanding. Task-specific fine-tuning consistently improves performance across all five capability families, particularly in cross-panel compositional reasoning. Joint training further yields broad improvements across multiple tasks, enabling compact VLMs to outperform substantially larger off-the-shelf open-weight models on our benchmark. The trained models also demonstrate improvements on several public chart benchmarks, providing evidence of transfer beyond MultiChartNet. 
Ablation studies further support the value of coordinated multi-panel supervision and suggest that conditioning view construction on reasoning objectives can benefit downstream learning. These findings highlight the value of scalable, task-oriented, and table-grounded supervision for complex chart understanding and reasoning.




Our contributions are summarized as follows: 



\begin{itemize}
    \item \textbf{Large-scale supervision dataset.} We introduce MultiChartNet, a large-scale dataset comprising 2.4M training examples spanning five complementary task families, and will publicly
    release it to support future research.

    \item \textbf{Task-aware data generation.}
    We propose a semantic view planning framework
    that organizes real-world tables into coordinated
    multi-panel charts according to learning objectives,
    enabling scalable, grounded supervision.

    \item \textbf{Empirical validation.}
    We demonstrate substantial improvements across
    three VLM families through task-specific and
    joint training, with promising transfer to
    public chart benchmarks.
\end{itemize}
\section{Related Work}
\label{sec:relatedwork}

\begin{table*}[t]
\centering
\footnotesize
\setlength{\tabcolsep}{4pt}
\caption{
Comparison with existing multi-chart datasets and
chart-understanding benchmarks. Multi-chart coverage is dedicated
(\cmark) or partial ($\sim$), including multi-panel
figures and separate chart images.
}
\label{tab:related_work}
\begin{tabular}{lccclc}
\toprule
Dataset &
\shortstack{Data Source} &
Size &
\shortstack{Training Data} &
Tasks &
\shortstack{Multichart} \\
\midrule
MultiChartQA & Real & 2K QA & \xmark &
Direct, comparison, sequential QA & \cmark \\

InterChart & Mixed & 5.2K QA & \xmark &
Factual, comparison, numerical QA & \cmark \\

ChartDiff & Real & 8.5K pairs & \cmark &
Comparative summarization & \cmark \\

DashboardQA & Real & 405 QA & \xmark &
Interactive, conversational QA & \cmark \\

ChartM$^3$ & Synthetic & 142K QA & \cmark &
Multi-step reasoning, multi-chart QA & $\sim$ \\

ECD & Synthetic & 322K QA & \cmark &
Descriptive, reasoning QA & $\sim$ \\

CharXiv & Real & 11.6K QA & \xmark &
Descriptive, reasoning QA & $\sim$ \\

SciVQA & Real & 21K QA & \cmark &
Scientific figure QA & $\sim$ \\

ReachQA & Synthetic & 22K QA & \cmark &
Recognition, reasoning QA & $\sim$ \\

SPIQA & Real & 270K QA & \cmark &
Scientific figure and document QA & $\sim$ \\

\midrule
\textbf{MultiChartNet} & Real tables &
\textbf{2.44M examples} & \cmark &
Reconstruction, summarization, comparison,
compositional QA, verification &
\cmark \\
\bottomrule
\end{tabular}
\end{table*}

\textbf{Chart datasets and synthetic data generation.}
Existing datasets, such as ChartQA~\cite{masry2022chartqa}, PlotQA~\cite{methani2020plotqa}, and ChartBench~\cite{xu2023chartbench}, have advanced chart understanding through diverse question-answering and
numerical reasoning tasks. To scale chart supervision, recent approaches have explored programmatic data generation. ChartNet~\cite{kondic2026chartnet} uses code-guided augmentation to generate diverse charts with aligned multimodal supervision, while ChartM$^3$~\cite{xu2025chartm3} and
ECD~\cite{yang2025effective} leverages programmatic synthesis for complex reasoning tasks, including multi-chart reasoning. In contrast, MultiChartNet
uses task-aware view planning to transform real-world tables into coordinated, complementary panels, explicitly linking visual representation construction to downstream learning objectives.

\noindent\textbf{Multi-chart understanding and reasoning.} Recent benchmarks highlight the challenges of reasoning across multiple charts. MultiChartQA~\cite{zhu2025multichartqa} evaluates multi-chart reasoning, including sequential multi-hop questions, while InterChart~\cite{iyengar2025interchart} studies reasoning over distributed chart information. ChartDiff~\cite{ye2026chartdiff} focuses on difference
summarization across related charts, and DashboardQA~\cite{kartha2025dashboardqa} extends cross-view reasoning to dashboards. Broader resources, such as CharXiv~\cite{wang2024charxiv},
SciVQA~\cite{borisova2025scivqa}, and SPIQA~\cite{pramanick2024spiqa}, also include multi-panel figures, although cross-panel integration is not their
primary supervision objective. Despite these advances, large-scale training data that combines coordinated multi-panel views, diverse cross-panel reasoning tasks, and verifiable supervision grounded in real-world tables remains limited (Table~\ref{tab:related_work}).

\noindent\textbf{Visualization recommendation and view planning.} Visualization recommendation has been studied on how to select informative views from structured data. Prior methods span constraint-based~\cite{moritz2019draco,
yang2023draco2}, learning-based~\cite{hu2019vizml, dibia2018data2vis}, multi-view~\cite{wu2022multivision}, and LLM-based~\cite{dibia2023lida} visualization recommendation. These methods primarily optimize visualizations for human exploration and analysis. MultiChartNet instead uses objective-conditioned view planning to construct coordinated visual evidence for downstream VLM training, while preserving provenance to the underlying source data. Accordingly, we evaluate the generated views through
their contribution to downstream chart understanding and reasoning, rather than treating human visualization preference as the primary objective.

\section{Method}

\label{sec:method}

\begin{figure*}[t]
\centering
\includegraphics[width=\textwidth]{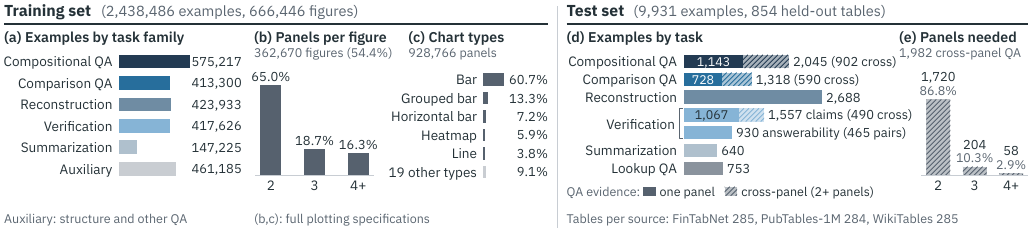}
\caption{MultiChartNet training (left) and test (right) statistics. (a) Distribution of 2.4M training examples by task family. (b) \# of panels per figure and (c) chart-type distribution, computed over 362,670 figures (54.4\%) with complete chart specifications. (d) Distribution of 9,931 test examples by task family. Solid and hatched regions indicate QA requiring one or multiple panels, respectively. (e) \# of panels required for 1,982 cross-panel QA questions.}
\label{fig:dataset}
\end{figure*}

MultiChartNet transforms real-world tables into
coordinated multi-panel charts through task-aware
semantic view planning, executable rendering, and
source-grounded supervision. The framework preserves source-cell provenance and inter-view relationships to guide task-oriented supervision generation and verify numerical answers (Figure~\ref{fig:approach}).

\subsection{Task-Aware Semantic View Planning}
\label{sec:planning}

\noindent\textbf{Semantic view planning.}
We collect FinTabNet, PubTables-1M, and WikiTables tables, filtering malformed or low-information inputs. Given a source table $T$ and objective $o$, an LLM (Gemma-4-31B-it) constructs views $\mathcal{V}=P(T,o)=\{V_1,\ldots,V_K\}$. It receives numbered rows and columns with headers, labels, values, and units. The planner produces structured view specifications, including source-cell indices, panel titles, chart types, axis labels, and transformations, together with inter-view semantic relationships and rationales. The structured views serve as inputs to executable chart rendering, while the semantic relationships and rationales guide downstream QA generation.

\noindent\textbf{Task-conditioned view construction.}
The view planner adapts how source information is selected, grouped, and transformed according to the intended learning objective, allowing the same source table to produce different complementary multi-panel representations. For example, objectives requiring complete numerical coverage organize source-table cells into semantically coherent views, while objectives emphasizing salient patterns select complementary views that highlight trends, comparisons, and relationships without requiring exhaustive coverage. Derived quantities, when introduced, are recomputed from source cells rather than freely generated by the LLM. In this way, learning objectives guide the construction of visual evidence tailored to downstream supervision needs (Section~\ref{sec:supervision}).

\noindent\textbf{Semantic grounding and constraints.}
Each planned view retains references to its source
cells, allowing plotted values and derived quantities
to be traced to their original data.
Transformations are validated against source-table
structure and unit compatibility, while missing
values are preserved. The planner avoids redundant views and transformations, and generated figures undergo additional numerical and visual validation (Section~\ref{sec:render}).

\subsection{View-to-Chart Rendering and Validation}
\label{sec:render}

Given the planned views, we use Gemma-4-31B-it to
generate executable plotting code with matplotlib
or seaborn. Each view is rendered as a panel, preserving its specified values, labels, and units. The generated figures undergo automated checks for numerical consistency with source data and visual quality, including legibility and layout. Programs failing these checks receive a repair attempt, followed by template-based rendering when necessary. Only figures passing validation are retained for
downstream supervision generation.

\begin{figure}[!b]
\centering
\includegraphics[width=\columnwidth]{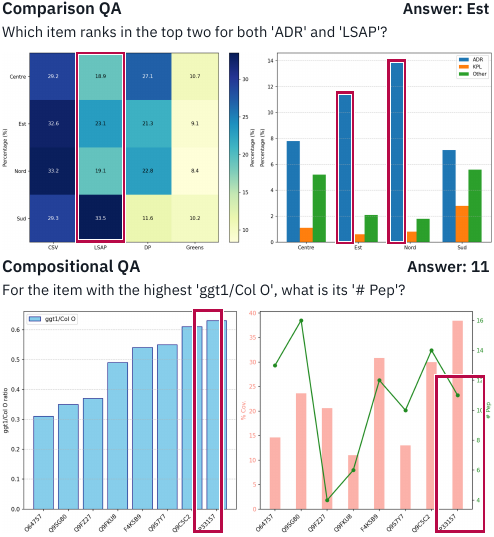}
\caption{Two cross-panel QA test examples with verbatim questions and gold answers; each question needs both panels. Renders are cropped to the plot areas; magenta boxes mark where each panel supplies part of the answer.}
\label{fig:taskex}
\end{figure}

\subsection{Grounded Task-Oriented Supervision}
\label{sec:supervision}

Beyond generating multi-panel charts, MultiChartNet
constructs task-specific supervision grounded in
the underlying source tables. The resulting
training targets span five complementary task
families: reconstruction, summarization, comparison,
compositional reasoning, and verification.
Inter-view semantic relationships and rationales
guide downstream QA generation, while source-cell
references enable numerical answers to be computed
or verified against the original tables.
Figure~\ref{fig:taskex} shows representative examples.

\noindent\textbf{Reconstruction.}
MultiChart2CSV requires recovering structured data
distributed across multiple panels. We generate
per-panel CSV targets for individual views and a
merged CSV that integrates the plotted information
across panels. Targets are derived from the planned
views, preserving shared identifiers, headers, units,
and hierarchical relationships.

\noindent\textbf{Summarization.}
MultiChart2Summary requires describing salient
patterns and relationships across panels.
Given the rendered figure and its underlying view
data, an LLM generates summaries highlighting
trends, comparisons, and notable observations.
Numerical claims are checked against plotted values
or computable relationships, providing
source-grounded numerical supervision.

\noindent\textbf{Comparison.}
Comparison QA evaluates relationships between
entities and measures across panels.
Questions involve pairwise comparisons, numerical
differences, rankings, and extrema, requiring
models to align shared entities and compare
values across complementary views.
Answers are computed from source-table values.

\noindent\textbf{Compositional reasoning.}
Compositional QA requires combining evidence
distributed across panels to derive an answer.
We consider three reasoning types:
\textbf{numerical reasoning}, which combines
multiple values through arithmetic operations;
\textbf{multi-hop reasoning}, where an intermediate
result identified in one panel determines what
must be retrieved from another; and
\textbf{temporal reasoning}, which integrates
information along a shared time dimension.
For each question, we record source-cell dependencies
and identify the panels containing the required
evidence, distinguishing cross-panel questions
from those answerable within a panel.

\noindent\textbf{Verification.}
Verification evaluates whether models can assess
claims and recognize insufficient visual evidence.
\textbf{Claim verification} assigns true or false
labels to chart-related statements using source data.
\textbf{Answerability verification} tests whether
questions remain answerable when panels are removed.
Using the recorded source-cell dependencies, we
construct paired instances: removing a required
panel yields an unanswerable target, whereas
removing an irrelevant panel preserves the original
answer. This construction tests whether models
respond appropriately to the presence or absence
of the specified evidence.

\noindent\textbf{Auxiliary supervision.}
Programmatic targets also cover chart structure, single-chart QA, paired-chart questions, and panel consistency.

\subsection{Dataset Construction and Quality}
\label{sec:dataset}

\noindent\textbf{Validation and filtering.}
We validate source-cell references and numerical transformations, apply the rendering checks in Section~\ref{sec:render}, and recompute numerical answers from source data. Recorded evidence dependencies determine whether each question is answerable from its assigned views and which panels it requires. Examples failing their construction checks are discarded.

\noindent\textbf{Dataset composition and splits.}
MultiChartNet contains 2,438,486 training examples over 666,446 multi-panel figures derived from 292,341 real-world tables. Each example includes a rendered figure, its source-table identifier, and task-specific supervision. A CSV rendering of that table is available for 95.7\% of examples; plotting code and full specifications cover 72.6\% of examples and 54.4\% of figures, and explicit per-panel cell lists cover 25.6\% of examples. Detailed metadata coverage and provenance statistics are provided in the Supplementary Material. The source tables span PubTables-1M (64\%), WikiTables (29\%), and FinTabNet (7\%). The dataset covers diverse chart types and panel configurations. To prevent leakage, we split data at the source-table level and remove training tables that duplicate
evaluation content.

The test set contains 9,931 examples from 854 held-out tables, balanced across FinTabNet (285), PubTables-1M
(284), and WikiTables (285). It includes 2,688 reconstruction examples, 640 summaries, 5,673 QA
examples, and 930 answerability verification records forming paired instances. Among the 1,982 cross-panel QA questions with panel dependencies, 1,720 (87\%)
require two panels, 204 (10\%) require three, and 58 (3\%) require four or more.

\noindent\textbf{Quality assessment.}
Beyond programmatic validation, we conduct an
automated visual audit of 300 stratified test
examples using Qwen3.8-27B and Gemma-4-31B-it
as evaluators. Given the rendered charts,
questions, and gold annotations, the evaluators
assess visual legibility, answer consistency
with the displayed evidence, and task-specific
requirements such as cross-panel dependencies.
Both evaluators detect 90--100\% of deliberately
corrupted QA cases, while also identifying
potential inconsistencies in the original
annotations, particularly for compositional
reasoning and summarization. As a sensitivity
analysis, excluding examples flagged by both
evaluators preserves the direction of all
joint-versus-base performance differences
on the audited sample. Additional audit details
and limitations are provided in the
Supplementary Material.

\section{Experiments}
\label{sec:exp}

\begin{figure*}[t]
\centering
\includegraphics[width=0.95\textwidth]{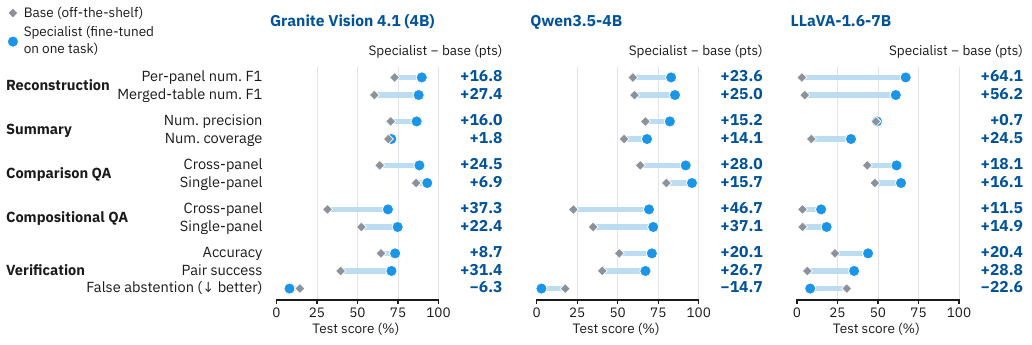}
\caption{
Task-specific performance on the MultiChartNet test set across three VLM families. Each row compares the off-the-shelf base model with its task-specific fine-tuned counterpart, with performance differences (in points) shown on the right. Joint training results and confidence intervals are reported in Table~\ref{tab:main}. Lower false abstention is better.
}
\label{fig:taskgain}
\end{figure*}

We investigate four questions: (1) whether
task-specific MultiChartNet supervision improves
individual chart-understanding capabilities;
(2) whether joint training supports multiple
capabilities within a single model;
(3) whether the learned capabilities generalize
to public benchmarks and unseen rendering styles;
and (4) how coordinated multi-panel supervision,
task-aware view planning, and training data scale
contribute to performance.

\subsection{Experimental Setup}
\label{sec:setup}

We evaluate three VLM families: Granite Vision 4.1
(4B)~\cite{granitevision2025,granitevision41},
Qwen3.5-4B~\cite{qwen35}, and
LLaVA-1.6-7B~\cite{liu2024llava15,liu2024llavanext}.
All models are fine-tuned using LoRA~\cite{hu2022lora}
(rank 16, alpha 32) for one epoch, with two seeds
per configuration. Task-specific models are trained
on their corresponding MultiChartNet task data,
while joint models combine supervision across all
five task families with general chart and visual
QA replay data, including Nemotron visual
QA~\cite{nvidia_nemotron_image_training_v3}.
We compare fine-tuned models with their base
counterparts and larger off-the-shelf open-weight
VLMs. The jointly trained Qwen3.5-4B additionally
uses adapter composition to retain general reasoning capabilities. Model-specific training configurations and data subsets are detailed in the supplement.

We report results on the source-table-disjoint
MultiChartNet test set (Sec.~\ref{sec:dataset}),
with duplicate table content removed to prevent
leakage. We additionally assess generalization
on public multi-chart and single-chart benchmarks.

Reconstruction is measured using per-panel and
merged-table numerical F1, and summarization using
numerical precision and coverage. Comparison and
compositional reasoning are evaluated by QA accuracy,
separately for cross-panel and single-panel questions.
Verification uses answer accuracy,
paired success, and false abstention. Paired success
requires correctly abstaining when necessary evidence
is removed while retaining the correct answer when
irrelevant evidence is removed. We report paired
95\% bootstrap confidence intervals clustered by
source table~\cite{efron1993bootstrap}, except where
noted. 

\subsection{Task Supervision Improves Each Task Family}
\label{sec:task}

Task-specific MultiChartNet training consistently
improves the corresponding capabilities across
all three VLM families (Figure~\ref{fig:taskgain}).
Reconstruction specialists improve per-panel F1
from 72.9 to 89.7 for Granite Vision 4.1, from 59.4 to 83.0
for Qwen3.5-4B, and from 3.0 to 67.1 for LLaVA-1.6-7B.
The largest gains occur in complex cross-panel
reasoning: compositional specialists improve
accuracy from 31.5 to 68.8 for Granite Vision 4.1 and from
22.6 to 69.3 for Qwen3.5-4B. Verification specialists
also substantially improve paired answerability,
from 39.6 to 71.0 for Granite Vision 4.1, 40.4 to 67.1
for Qwen3.5-4B, and 6.5 to 35.3 for LLaVA-1.6-7B.
These results demonstrate the effectiveness of grounded, task-oriented supervision constructed from coordinated multi-panel views.

\subsection{Joint Multi-Task Learning}
\label{sec:joint}

\begin{table*}[t]
\centering\footnotesize\setlength{\tabcolsep}{3pt}
\caption{Task-level results on MultiChartNet test (\%, 8,192-token cap). Joint models average two training seeds. Base is the released model without adaptation. $\Delta$ is the difference of the displayed means in points; paired intervals use common scorable items. For false abstention ($\downarrow$) lower is better, so a negative $\Delta$ is an improvement. $^\dagger$The paired 95\% interval of the seed-mean $\Delta$ includes zero. }\label{tab:main}
\begin{tabular}{@{}l l r r r@{\hspace{6pt}} r r r@{\hspace{6pt}} r r r@{\hspace{6pt}} r@{\hspace{6pt}} r@{}}
\toprule
 &  & \multicolumn{3}{c}{Granite Vision 4.1 (4B)} & \multicolumn{3}{c}{Qwen3.5-4B} & \multicolumn{3}{c}{\shortstack{LLaVA-1.6-7B}} & \multicolumn{2}{c}{Larger zero-shot} \\
\cmidrule(lr){3-5}\cmidrule(lr){6-8}\cmidrule(lr){9-11}\cmidrule(lr){12-13}
Family & Metric & Base & Joint & $\Delta$ & Base & Joint & $\Delta$ & Base & Joint & $\Delta$ & \shortstack{Qwen3.8\\27B} & \shortstack{Gemma-4\\31B-it} \\
\midrule
\multirow{2}{*}{Reconstruction} & Per-panel numeric F1 & 72.9 & 87.3 & +14.4 & 59.4 & 73.8 & +14.4 & 3.0 & 39.1 & +36.1 & 68.7 & 48.3 \\
 & Merged-table numeric F1 & 60.4 & 83.5 & +23.1 & 60.3 & 77.7 & +17.4 & 4.8 & 33.2 & +28.4 & 71.4 & 51.1 \\
\addlinespace[3pt]
\multirow{2}{*}{Summary} & Num.\ precision & 70.5 & 86.0 & +15.5 & 67.0 & 76.4 & +9.4 & 48.7 & 47.7 & $-$1.0$^\dagger$ & 69.4 & 64.2 \\
 & Num.\ coverage & 69.0 & 67.9 & $-$1.1$^\dagger$ & 54.0 & 61.2 & +7.2 & 8.8 & 27.1 & +18.3 & 49.9 & 32.7 \\
\addlinespace[3pt]
\multirow{2}{*}{Comparison QA} & Cross-panel & 63.7 & 82.5 & +18.8 & 63.9 & 84.6 & +20.7 & 43.4 & 58.1 & +14.7 & 75.4 & 71.7 \\
 & Single-panel & 86.1 & 91.7 & +5.6 & 80.1 & 93.6 & +13.5 & 48.1 & 62.6 & +14.5 & 88.6 & 85.7 \\
\addlinespace[3pt]
\multirow{2}{*}{Compositional QA} & Cross-panel & 31.5 & 57.8 & +26.3 & 22.6 & 55.2 & +32.6 & 3.4 & 11.2 & +7.8 & 40.5 & 25.6 \\
 & Single-panel & 52.4 & 66.7 & +14.3 & 34.8 & 57.9 & +23.1 & 3.4 & 12.9 & +9.5 & 53.2 & 31.1 \\
\addlinespace[3pt]
\multirow{3}{*}{Verification} & Accuracy & 64.5 & 67.4 & +2.9$^\dagger$ & 51.0 & 70.4 & +19.4 & 23.4 & 35.6 & +12.2 & 52.0 & 57.8 \\
 & Pair success & 39.6 & 63.9 & +24.3 & 40.4 & 61.6 & +21.2 & 6.5 & 25.2 & +18.7 & 45.6 & 49.9 \\
 & False abstention $\downarrow$ & 14.4 & 16.3 & +1.9$^\dagger$ & 17.6 & 4.1 & $-$13.5 & 30.8 & 23.7 & $-$7.1 & 27.7 & 17.0 \\
\bottomrule
\end{tabular}
\end{table*}

\noindent\textbf{Broad improvements across capabilities.}
Joint MultiChartNet training yields improvements
across multiple chart-understanding tasks
(Table~\ref{tab:main}). Compared with their base
counterparts, joint models significantly improve
eight of eleven metrics for Granite Vision 4.1, all eleven
for Qwen3.5-4B, and ten for LLaVA-1.6-7B. Particularly strong
gains occur in cross-panel compositional reasoning,
with improvements of 26.3, 32.6, and 7.8 points,
respectively. Verification pair success also
improves substantially across all three models.
These results demonstrate that a single model
can learn complementary chart-understanding
capabilities through joint supervision.

Task-specific specialists remain stronger on
certain tasks, particularly structured reconstruction
and multi-step reasoning. For example, Granite Vision 4.1 achieves 57.8 cross-panel compositional accuracy
under joint training, compared with 68.8 under task specialized training. Thus, joint training provides broader capability improvements while retaining some
tradeoffs relative to task-specific optimization.
Additional structural reconstruction evaluation
using RMS-F1~\cite{liu2023deplot} is reported in
the supplement.

\noindent\textbf{Comparison with larger VLMs.}
Despite their smaller size, MultiChartNet-trained
models outperform substantially larger open-weight
VLMs on our test set. The jointly trained Granite Vision 4.1 model (4B)
outperforms Qwen3.8-27B~\cite{qwen38} on all eleven
metrics and Gemma-4-31B-it~\cite{gemma4} on ten,
with 21 of 22 comparisons statistically significant
after Holm correction~\cite{holm1979}.
The jointly trained Qwen3.5-4B model outperforms both larger models across all eleven metrics.
On 1,492 cross-panel test questions, the jointly trained Granite Vision 4.1 model correctly answers 220 questions missed
by both larger models, compared with 41 questions
showing the reverse pattern.
These findings highlight the effectiveness of
targeted multi-panel supervision for improving
compact VLMs, beyond relying solely on model scale.

\subsection{Generalization Beyond MultiChartNet}
\label{sec:public}

\begin{table*}[t]
\centering\footnotesize\setlength{\tabcolsep}{3pt}
\caption{Performance on public chart-understanding benchmarks (\%). Joint model results are averaged over two training seeds; $\Delta$ denotes joint-minus-base performance in points. $\Delta$ vs ctl.\ compares the Granite joint model with the equal-row CSV-only tiled control using the same training seed.
$^d$ indicates development benchmarks; all others
are held out. $^\dagger$ indicates that the paired 95\% bootstrap confidence interval includes zero; unmarked
differences exclude zero.}\label{tab:public}
\begin{tabular*}{\textwidth}{@{\extracolsep{\fill}}l*{10}{r}}
\toprule
 & \multicolumn{4}{c}{Granite Vision 4.1} & \multicolumn{3}{c}{Qwen3.5-4B} & \multicolumn{3}{c}{LLaVA-1.6-7B} \\
\cmidrule(lr){2-5}\cmidrule(lr){6-8}\cmidrule(l){9-11}
Benchmark & Base & Joint & $\Delta$ & \shortstack{$\Delta$\\vs ctl.} & Base & Joint & $\Delta$ & Base & Joint & $\Delta$ \\
\midrule
\multicolumn{11}{@{}l}{\textit{Multi-chart}} \\
\quad MultiChartQA (judge)$^d$ & 48.6 & 53.4 & +4.8 & +6.9 & 80.6 & 81.5 & +0.9$^\dagger$ & 22.4 & 31.9 & +9.5 \\
\quad InterChart (judge) & 39.5 & 42.8 & +3.3$^\dagger$ & +4.2 & 40.4 & 46.3 & +5.9 & 15.3 & 17.6 & +2.3$^\dagger$ \\
\midrule
\multicolumn{11}{@{}l}{\textit{Other public QA (retention)}} \\
\quad ChartQA$^d$ & 87.8 & 88.3 & +0.5$^\dagger$ & +0.3$^\dagger$ & 85.1 & 86.3 & +1.2 & 52.6 & 65.9 & +13.3 \\
\quad ChartQAPro (proxy)$^d$ & 26.4 & 27.2 & +0.8$^\dagger$ & +1.2$^\dagger$ & 28.1 & 28.2 & +0.1$^\dagger$ & 14.9 & 17.2 & +2.3 \\
\quad ChartQAPro (official) & 38.2 & 38.9 & +0.7$^\dagger$ & +1.9 & 37.0 & 40.0 & +3.0 & 21.8 & 19.8 & $-$2.0 \\
\quad CharXiv (reasoning) & 50.3 & 53.1 & +2.8 & +1.3$^\dagger$ & 66.2 & 66.1 & $-$0.1$^\dagger$ & 19.4 & 23.0 & +3.6 \\
\quad PlotQA & 93.0 & 90.7 & $-$2.3 & $-$2.4 & 87.6 & 88.7 & +1.1 & 55.9 & 57.1 & +1.2$^\dagger$ \\
\quad ChartBench & 66.0 & 72.5 & +6.5 & +1.5 & 67.4 & 69.6 & +2.2 & 16.8 & 22.9 & +6.1 \\
\bottomrule
\end{tabular*}
\end{table*}

\noindent\textbf{Transfer to public multi-chart benchmarks.}
We examine whether MultiChartNet training
generalizes beyond our generated figures using
MultiChartQA~\cite{zhu2025multichartqa} and
InterChart~\cite{iyengar2025interchart}.
These benchmarks evaluate complementary forms
of multi-chart reasoning, including comparisons,
multi-hop questions, and information integration
across distributed charts.

As shown in Table~\ref{tab:public}, MultiChartNet
training improves performance on public multi-chart
benchmarks, with significant gains on MultiChartQA
for Granite Vision 4.1 and LLaVA-1.6-7B and on InterChart for Qwen3.5-4B.
Granite Vision 4.1 improves by 4.8 points on MultiChartQA,
while Qwen3.5-4B gains 5.9 points on InterChart.
MultiChartQA serves as a development benchmark,
while InterChart provides an independent
held-out evaluation. Under an alternative rule-based
InterChart diagnostic, the Qwen3.5-4B gain is smaller
and not statistically significant.
Overall, these results provide evidence of transfer
beyond MultiChartNet, although improvements vary
across models and benchmarks.

\noindent\textbf{Robustness to rendering variations.}
To examine whether improvements depend on the
original chart-rendering style, we re-render
1,000 test questions using five unseen matplotlib
themes and plotly while preserving their underlying
data and questions. Joint models retain their
QA improvements over base across these settings.
For Granite Vision 4.1, the gains are 9.9 points under unseen
themes and 13.0 points with plotly, compared with
14.2 points on the original figures.
However, its advantage over Qwen3.8-27B decreases
to a statistical tie under both re-rendering
settings. These results indicate that the
improvements extend beyond the original rendering
styles, while revealing remaining sensitivity
to visual presentation (see Supplementary Material).

\noindent\textbf{Retention of general chart understanding.}
We further evaluate single-chart benchmarks,
including ChartQA~\cite{masry2022chartqa},
ChartQAPro~\cite{masry2025chartqapro},
CharXiv~\cite{wang2024charxiv},
PlotQA~\cite{methani2020plotqa}, and
ChartBench~\cite{xu2023chartbench}, to assess
retention of general chart-understanding capabilities.
The jointly trained models maintain or improve
performance on most evaluated benchmarks.
For example, Granite Vision 4.1 improves by 2.8 points
on CharXiv and 6.5 points on ChartBench,
although it decreases by 2.3 points on PlotQA.
These results suggest broad, but not universal,
retention of general chart-understanding skills.

\subsection{Ablation Studies and Analysis}
\label{sec:abl}

\begin{figure}[t]
\centering
\includegraphics[width=\columnwidth]{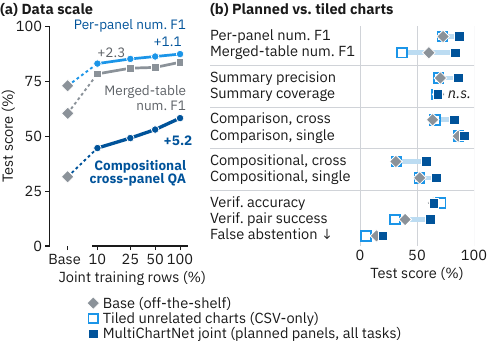}
\caption{
Ablations on Granite Vision 4.1 jointly trained model
using the MultiChartNet test set.
(a) Performance across training-data scales;
diamonds indicate the base model, and labels
show gains from 50\% to 100\% training data.
(b) Comparison of the base model, unrelated
tiled charts with CSV-only supervision, and
MultiChartNet joint training with coordinated
panels and multi-task supervision.
Cross and single denote cross- and single-panel
QA; n.s.\ indicates a joint-versus-control
95\% confidence interval including zero.
Lower false abstention is better.
}
\label{fig:ablation}
\end{figure}

\noindent\textbf{Coordinated multi-panel training
versus generic tiling.}
We investigate whether generic tiled-chart
training with reconstruction-only supervision
can reproduce MultiChartNet's gains.
For this comparison, we replace the 665,372
MultiChartNet examples in the Granite Vision 4.1
joint fine-tuning mixture with an equal number
of tiled ChartNet examples, constructed by
randomly combining unrelated single charts
with CSV-only targets~\cite{kondic2026chartnet}.
The remaining 372,463 general training examples
and training settings are held fixed
(Figure~\ref{fig:ablation}b).

The tiled control performs similarly to base
on per-panel reconstruction F1 (72.2 vs.\ 72.9)
and cross-panel compositional QA (32.0 vs.\ 31.5).
In contrast, MultiChartNet training outperforms
the control by 15.2 points in per-panel F1 and
26.2 points in cross-panel compositional QA.
The tiled control also achieves substantially
lower verification pair success (30.8 vs.\ 61.9),
despite favorable individual verification metrics.
These results demonstrate that the combination
of coordinated multi-panel data and task-rich
supervision is more effective than generic
tiled-chart training, without isolating the
contribution of each component independently.

\noindent\textbf{Effect of question-family-aware planning.}
We investigate whether conditioning view construction
on specific reasoning objectives improves downstream
learning. We compare a question-family-aware planning
variant with the released semantic planner, which
does not condition on individual question families,
and heuristic splitting. The question-family-aware
variant uses comparison or multi-hop task rules to
guide the selection and organization of visual evidence.

Question-family-aware planning outperforms the released
planner by 2.64 points (Holm-adjusted 97.5\%
CI [1.44, 3.84]), with the largest improvement
in multi-hop reasoning (+5.34 points).
Comparison QA changes little ($-0.06$ points).
Question-family-aware planning performs comparably
to heuristic splitting on the primary test, but
outperforms the released planner by 4.18 points
on the registered held-out evaluation.

When training is restricted to questions answerable
under all three planning strategies, the advantage
over the released planner disappears
($-0.25$ points; 95\% CI [$-1.08$, 0.59]).
These findings suggest that conditioning view
construction on specific reasoning objectives
can shape the visual evidence available for
generating answerable cross-panel questions,
thereby influencing downstream supervision.
However, matching training row counts does not
ensure equal source-table coverage or
answerable-question yield, and the intersection
analysis does not independently establish the
mechanism behind the end-to-end gains
(see Supplementary Material).

\noindent\textbf{Effect of training-data scale.}
We examine the effect of training-data scale
using nested subsets of the joint training data
(Figure~\ref{fig:ablation}a).
With half of the training examples, per-panel
reconstruction F1 is only 1.1 points below
the full-data model, while cross-panel
compositional reasoning accuracy remains
5.2 points lower.
This suggests that complex cross-panel reasoning
continues to benefit from larger training
configurations after numerical reconstruction
begins to saturate. Because scaling the training
mixture also increases optimization steps,
this experiment does not isolate the effect
of additional unique data at fixed compute.

\section{Conclusion}
\label{sec:conclusion}

We introduced MultiChartNet, a large-scale dataset for multi-panel chart understanding built through task-aware semantic view planning. By organizing real-world tabular data into complementary views according to learning objectives, our framework enables scalable generation of coordinated multi-panel charts and grounded supervision across five task families. Inter-view semantic relationships guide downstream QA generation, while source-cell provenance supports numerical verification. Experiments across three VLM families demonstrate substantial improvements
from both task-specific and joint training, particularly in cross-panel compositional reasoning. Compact models trained on MultiChartNet also outperform larger open-weight models on our test set and show encouraging transfer to public chart benchmarks. These findings highlight task-aware organization of visual evidence as a promising direction for developing VLMs
capable of more complex, grounded reasoning across multiple charts.

\section{LLM Usage Statement}

We used open-weight large language models in the proposed synthetic data generation pipeline, including LLM-based task-aware view planning, plotting-code generation, and task-oriented supervision generation. Specifically, Gemma-4-31B-it was used for task-aware semantic view planning and plotting-code generation, while Qwen3.8-27B and Gemma-4-31B-it were used for automated quality assessment of generated examples. Programmatic checks were additionally applied to validate numerical consistency and rendering. We also used Claude Opus to assist with manuscript drafting and language refinement. The authors were responsible for the research methodology, experimental design, analysis, and final manuscript content.
\label{sec:main_end}

{
    \small
    \bibliographystyle{ieeenat_fullname}
    \bibliography{main}
}

\clearpage
\setcounter{page}{1}
\maketitlesupplementary
\label{sec:supp_exp}
\setcounter{section}{0}
\setcounter{subsection}{0}

\section{Source Data and Dataset Statistics}
\label{sec:supp_data}

\begin{figure*}[t]
\centering
\includegraphics[width=\textwidth]{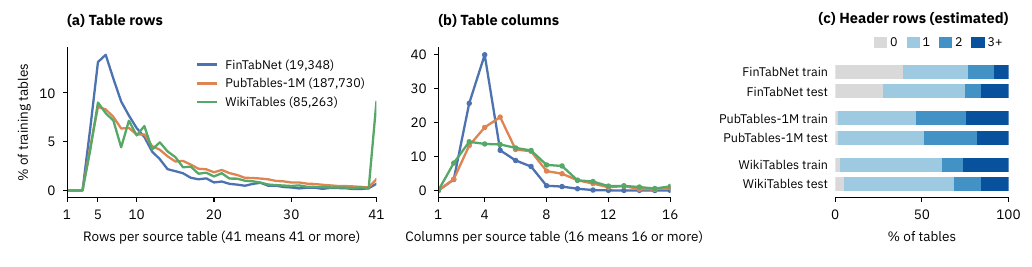}
\caption{Source-table size and structural distributions.
(a, b) Distributions of row and column counts across
training tables in each source dataset, with the last
bin including all larger tables.
(c) Distribution of estimated header-row counts for
training and test tables.}
\label{fig:supp_datasrc}
\end{figure*}

MultiChartNet draws source tables from three public datasets:
FinTabNet~\cite{zheng2021gte} (financial reports),
PubTables-1M~\cite{smock2022pubtables} (scientific articles),
and WikiTables~\cite{bhagavatula2015tabel} (Wikipedia).
Table~\ref{tab:supp_sources} summarizes their
characteristics, while Figure~\ref{fig:supp_datasrc}
illustrates table-size and header-structure distributions.

We exclude malformed tables and those without numerical
values associated with usable row or column labels before
passing the source tables to the view planner.
Training and test sets are separated at the source-table
level, with duplicate evaluation content removed from
training to prevent leakage.

The source tables vary in size and structure, including
multi-row headers, merged cells, and numerical measures
with different units. These characteristics motivate
task-aware view planning, which selects and organizes
relevant information into complementary chart panels
according to the learning objective.

\begin{table*}[t]
\centering
\small
\setlength{\tabcolsep}{5pt}
\begin{tabular}{llrrrrrr}
\toprule
 & & \multicolumn{2}{c}{Source tables} & &
 \multicolumn{3}{c}{Training tables with characteristic (\%)} \\
\cmidrule(lr){3-4}
\cmidrule(lr){6-8}
Corpus & Domain & Train & Test & Train examples &
Multi-row headers & Merged cells & Explicit units \\
\midrule
FinTabNet & Financial reports &
19,348 & 285 & 177,261 & 23.4 & 47.5 & 35.0 \\
PubTables-1M & Scientific articles &
187,730 & 284 & 1,666,986 & 53.1 & 51.1 & 28.9 \\
WikiTables & Wikipedia &
85,263 & 285 & 594,239 & 38.3 & 29.5 & 4.3 \\
\midrule
Total & &
292,341 & 854 & 2,438,486 & -- & -- & -- \\
\bottomrule
\end{tabular}

\caption{Source datasets used in MultiChartNet.
Train and test counts refer to distinct source tables,
while training examples count generated supervision
instances. Multi-row headers indicate tables with at
least two header rows; merged cells indicate tables
containing cells spanning multiple rows or columns;
and explicit units indicate tables with measurement
units stated in headers or labels.
The three percentages are computed over training
tables in each corpus.}
\label{tab:supp_sources}
\end{table*}

\paragraph{Released metadata and provenance.}
Each released example includes a rendered image and
source-table identifier. Additional metadata, including
source-table CSVs, plotting specifications, planner outputs,
and explicit per-panel cell references, is available for
subsets of the release
(Table~\ref{tab:supp_provenance_fields}).
Plotting code and full specifications are retained for
54.4\% of figures, while explicit per-panel source-cell
lists are available for 19.0\%, limiting the extent
to which the complete generation and grounding process
can be reconstructed from the release.

\begin{table}[t]
\centering
\small
\setlength{\tabcolsep}{4pt}
\begin{tabular}{lrr}
\toprule
Retained field & Examples (\%) & Figures (\%) \\
\midrule
Source-table identifier & 100.0 & 100.0 \\
Rendered image & 100.0 & 100.0 \\
Source-table CSV & 95.7 & 94.5 \\
Plotting code and full specification & 72.6 & 54.4 \\
Planner plan text & 46.2 & 34.9 \\
Explicit per-panel cell lists & 25.6 & 19.0 \\
\bottomrule
\end{tabular}

\caption{Availability of provenance metadata in the
released MultiChartNet dataset. Percentages are
computed over 2,438,486 training examples and
666,446 distinct figures. Per-panel cell-list
coverage uses the release audit's strict criterion
for examples and its per-image criterion for figures
(at least one list per image).}
\label{tab:supp_provenance_fields}
\end{table}

\section{Data Generation and Representative Prompts}
\label{sec:supp_generation}

\subsection{Task-Aware View Planning}

\lstset{basicstyle=\scriptsize\ttfamily,breaklines=true,columns=fullflexible,keepspaces=true,showstringspaces=false,literate={×}{{\ensuremath{\times}}}1}
MultiChartNet uses different planning prompts for
task objectives.
For reconstruction (MultiChart2CSV), the planner
partitions the source table's numerical cells into
non-overlapping rectangular views, aiming to cover
each numeric cell exactly once while preserving
semantic groupings, identifiers, and units.
For summarization (MultiChart2Summary), the planner
selects complementary views highlighting salient
patterns and relationships without requiring
exhaustive numerical coverage. Both prompts instruct the planner to
preserve source-cell references and specify
grounded transformations rather than inventing
numerical values. Figure~\ref{fig:supp_alltask}
illustrates how the same source table yields
different views under these objectives.

{\small

\textbf{Representative view-planning prompt.}
MultiChartNet's summarization views were planned using a prompt built from three parts in order: a shared base instruction, a summarization task block, and an output schema.
\begin{lstlisting}
You are a task-aware table view planner.

Given one source table and one target task, create a list of smaller tables/views
that best represent the source data for that task.

First understand the source-table semantics:
- rows, columns, entities, and metrics
- headers, sub-headers, row groups, and hierarchy
- temporal dimensions
- units and scale
- totals, subtotals, averages, percentages, and derived metrics
- ranges, intervals, uncertainty, and missing values

General rules:

1. Semantics first
   - Build views based on the meaning and structure of the source table, not only row/column position.
   - Preserve meaningful hierarchy and semantic groupings.

2. Units
   - Every numeric field must preserve a valid unit from the source table when one exists.
   - Preserve scale such as %, USD million, thousands, ms, kg, ×10^3, etc.
   - Do not silently remove, change, or mix incompatible units.

3. Range values
   - Preserve ranges whenever possible.
   - If a range cannot be plotted directly, use a representative scalar, preferably the midpoint.
   - Record the original range and the rule used to obtain the scalar.

4. Grounding
   - Every generated value must be grounded in the source table.
   - For aggregated or derived values, record the operation and source values.
   - Do not invent values or treat missing values as zero.

5. Task relevance
   - Use all source data only when the task requires broad coverage.
   - Otherwise, keep only the information relevant to the task.
   - Do not create unnecessary views or transformations.

6. No answer leakage
   - Do not explicitly encode the final answer, ranking, comparison result, or reasoning conclusion unless that representation is required by the task.

7. View count
   - There is no fixed number of views.
   - Generate only the number of views needed for the task.

For each view, return:
- name
- role
- source_scope
- transformation
- units
- table
- relationship_between_views
- short_rationale

Task: Summarization

Create views that capture the important meaning of the full source table.

Instructions:
- First examine the source hierarchy.
- When meaningful hierarchy exists, use headers, sub-headers, row groups, and parent-child structure as the primary organization of the views.
- The views should provide semantic coverage of the full source table, but they do not need to preserve every source cell.
- If the source table contains detailed data without an explicit summary level, create grounded aggregate or summary views when useful.
- Select views that expose the most important:
  - overall patterns
  - subgroup differences
  - trends or relationships
  - notable exceptions
- Do not force an overview-to-detail structure when the source hierarchy suggests a better organization.
- Do not add transformations that do not help summarize the table.
- Keep every selected, aggregated, or derived value grounded in the source table.

Main objective:
full table -> semantically meaningful views -> faithful high-level understanding

Output format (strict). Values are never written by you: every view references source cells by (row, col) index, and any aggregated or derived value is given as an operation over source cells, which the system recomputes.

Return ONLY JSON:
{"views":[{
    "name":..., 
    "role":..., 
    "source_scope":..., 
    "transformation":..., 
    "units":...,
    "relationship_between_views":..., 
    "short_rationale":...,
    "chart_type": one of the chart types below (follow the shape rules),
    "x_axis": "rows" | "cols",
    "rows":[row indices], "cols":[col indices],
    // a rectangle of source numeric cells (omit or [] for a purely derived view)
    "derived":[{"label":..., "op": "sum"|"mean"|"diff"|"pct_change"|"midpoint", 
    "cells":[[r,c],...]}]
    //optional; diff/pct_change use exactly 2 cells (a, b): a-b, 100*(a-b)/b
}]}

Render the views as panels of ONE multi-panel figure, so produce at least 2 views.
{rules}

Source table:
{table}
\end{lstlisting}
}

For derived views, the planner specifies operations
such as aggregation or percentage change over referenced
source cells, and the pipeline computes the corresponding
numerical values. The structured output also records
each view's semantic role, its relationship to other
views, and a short rationale for its selection.

%
%
%

\subsection{Chart Rendering and Supervision Generation}

Given the planned views, Gemma-4-31B-it generates
executable plotting code that preserves their specified
numerical values, labels, and units. Summaries are
generated using both the rendered multi-panel figure
and its underlying structured panel data. The summary
prompt emphasizes salient trends, comparisons, and
inter-panel relationships, while numerical claims
are checked against plotted values. Rendering validation
and filtering are described in
Section~\ref{sec:supp_quality}.

\paragraph{Source-grounded QA generation.}
Questions are instantiated from task-specific templates
using source-table labels and values
(Table~\ref{tab:supp_qa_templates}).
The planner's semantic relationships and rationales
provide task-relevant context for identifying
relationships and reasoning operations across views,
where applicable.
Answers are computed or verified using source-cell
references, including arithmetic operations for
questions that cannot be answered by direct cell lookup.
Recorded source-cell dependencies identify the panels
required to answer each question, supporting both
cross-panel reasoning and answerability verification.

Whether a question requires cross-panel reasoning
depends on the distribution of its required evidence
across the planned views, rather than on its question
template alone. For answerability verification,
the recorded dependencies identify panels whose removal
makes a question unanswerable.

\begin{table*}[t]
\centering\small
\setlength{\tabcolsep}{4pt}
\begin{tabular}{@{}lll@{}}
\toprule
Task Family & Question Type & Representative question template (labels in quotes are filled from the table) \\
\midrule
Lookup & Value & What is the value of `\emph{col}' for `\emph{row}'? \\
\addlinespace
Comparison & Extremum & Which item has the highest (lowest) `\emph{col}'? \\
 & Pairwise & Is `\emph{col}' for `\emph{row}$_1$' greater than for `\emph{row}$_2$'? \\
 & Both measures & Is `\emph{row}$_1$' higher than `\emph{row}$_2$' in both `\emph{col}$_1$' and `\emph{col}$_2$'? \\
 & Top two in both & Which item ranks in the top two for both `\emph{col}$_1$' and `\emph{col}$_2$'? \\
\addlinespace
Compositional & Difference & What is the difference in `\emph{col}' between `\emph{row}$_1$' and `\emph{row}$_2$'? \\
\quad (numerical) & Change & By how much did `\emph{row}' change from \emph{year}$_1$ to \emph{year}$_2$? Give a signed number. \\
 & Percent change & What was the percent change in `\emph{row}' from \emph{year}$_1$ to \emph{year}$_2$? Give the signed percent, one decimal. \\
 & Total & What is the combined `\emph{col}' of `\emph{row}$_1$', `\emph{row}$_2$'[, `\emph{row}$_3$']? \\
Compositional & Multi-hop & For the item with the highest (lowest) `\emph{col}$_1$', what is its `\emph{col}$_2$'? \\
\quad (multi-hop) & & \\
Compositional & Largest increase & In which year did `\emph{row}' increase the most compared with the previous year shown? \\
\quad (temporal) & Hop from year & In the year when `\emph{row}$_1$' increased the most compared with the previous year shown, what was `\emph{row}$_2$'? \\
\addlinespace
Claim & Value & True or false: `\emph{col}' for `\emph{row}' is \emph{value}. \\
\quad (verification) & Extremum & True or false: `\emph{row}' has the highest `\emph{col}'. \\
 & Both measures & True or false: `\emph{row}$_1$' is higher than `\emph{row}$_2$' in both `\emph{col}$_1$' and `\emph{col}$_2$'. \\
\addlinespace
Answerability & Pair & Any of the above, asked on two edited copies of the figure with ``If the figure does not contain \\
\quad (verification) & & the information needed, answer Unanswerable.'' appended (see Figure~\ref{fig:supp_alltask}). \\
\bottomrule
\end{tabular}
\caption{Representative question templates used for
source-grounded QA generation. \emph{row} and \emph{col} stand for the row and column labels of the source table; for time series either one can be the time axis. Temporal templates need at least three time points.}
\label{tab:supp_qa_templates}
\end{table*}

\section{Data Filtering and Quality Assessment}
\label{sec:supp_quality}

\subsection{Data Filtering}

MultiChartNet applies filtering at three stages:
source-table screening before view planning
(Section~\ref{sec:supp_data}), automated validation
of rendered figures, and filtering of invalid
or ambiguous QA supervision.

\paragraph{Rendered-figure validation.}
Generated figures undergo automated checks for
numerical coverage, consistency between source
and plotted values, text legibility, scale
coherence, and appropriate handling of temporal
labels. For summarization, numerical claims must
also be supported by plotted values or quantities
derived from them. When generated plotting code
fails to execute, the pipeline attempts one repair
before falling back to a template-based renderer;
fallback figures undergo the same validation checks.

\begin{figure*}[t]
\centering
\includegraphics[width=\textwidth]
{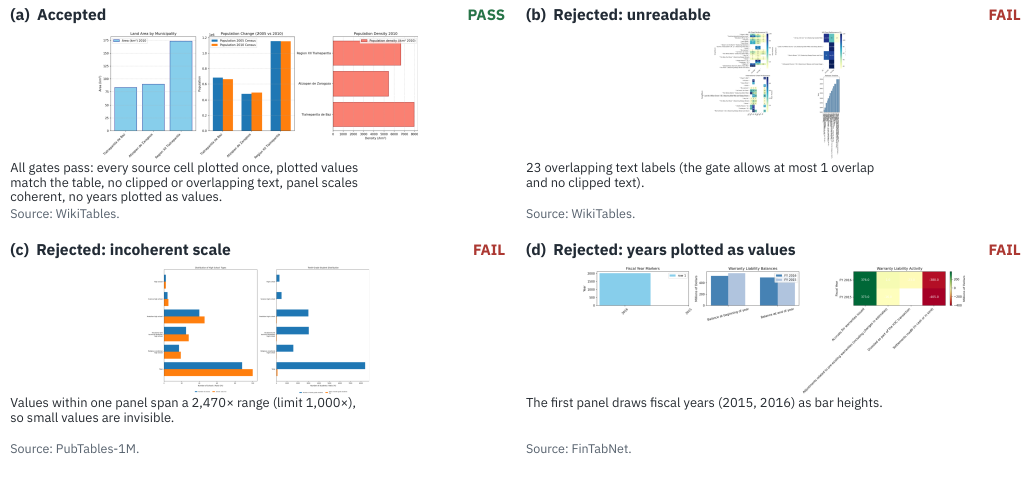}
\caption{
Examples of automated rendering validation.
(a) A reconstruction figure satisfying all
acceptance criteria. (b--d) Generated figures
rejected for individual validation failures.
All examples are unmodified outputs from the
generation pipeline.
}
\label{fig:supp_filter_examples}
\end{figure*}

In the largest generation run, 76.3\% of
reconstruction figures and 70.4\% of
summarization figures passed validation.
Text readability was the most frequent cause
of rejection, followed by incoherent numerical
scales. Figure~\ref{fig:supp_filter_examples}
illustrates representative accepted and
rejected figures.

The automatic checks verify the presence of
expected values but do not guarantee their
correct association with labels. To examine
this limitation, we additionally compared
10,108 plotted bars across 540 test
reconstruction figures against their reference
cells, identifying one figure with an incorrect
value-to-label association. This check covers
figures with matchable bars and does not establish
correctness across all chart types.

\paragraph{QA validity and filtering.}
Although QA answers are computed from source
tables, some questions may remain ambiguous
or unsupported by the rendered charts.
We therefore exclude questions involving
aggregate rows (e.g., totals or averages),
uninformative placeholder labels, or gold
answers contradicted by independent source-table
recomputation. Table~\ref{tab:supp_removed_examples}
illustrates representative exclusion criteria.

The filtering process removed 546 of 6,219
test QA examples and 33 of 498 answerability
verification pairs.

\begin{table*}[t]
\centering\small
\setlength{\tabcolsep}{4pt}
\begin{tabular}{@{}p{0.2\textwidth}p{0.47\textwidth}p{0.1\textwidth}p{0.17\textwidth}@{}}
\toprule
Exclusion criterion & Example Question & Original Gold & Reason for exclusion \\
\midrule
Aggregate answer & Which item has the highest `Top-10'? & Totals & The answer is a totals row, not an item. \\
Aggregate row among compared cells & For the item with the lowest `Regular Cab', what is its `Quad Cab'? & 8 & The compared rows include a Total row. \\
Placeholder label & What is the value of `2013' for `row 5'? & 1820300 & `row 5' is an index, not a label a reader can find. \\
Checker mismatch & True or false: `Accumulated other comprehensive income (loss)' has the highest `2016'. & True & Recomputing from the recorded cells gives a different answer. \\
\bottomrule
\end{tabular}
\caption{Representative QA examples excluded during
dataset filtering. Each example illustrates an
exclusion criterion. Questions and original
gold answers are shown before filtering; these
examples are not included in the cleaned test set.}
\label{tab:supp_removed_examples}
\end{table*}

\subsection{Quality Assessment}
\label{sec:supp_audit}

\paragraph{Supervision consistency.}
We independently assess the consistency of
generated supervision with source tables and
rendered figures. On a random sample of 2,000 per-panel
reconstruction targets, every CSV reproduces
the plotted values recorded at generation time.
An earlier run of this check reported 125
mismatches. All of them were values written in
scientific notation that the comparison parser
did not read, and none remained after those
CSVs were rewritten in plain notation. Independent
recomputation of QA answers also identified
68 inconsistent test examples, which were
removed during cleaning.

\paragraph{Visual-validity audit.}
We further evaluate 300 stratified test units
(60 per task family) using Qwen3.8-27B and
Gemma-4-31B-it as automated judges.
The audit examines whether chart content is
legible, reference answers are supported by
the displayed evidence, cross-panel questions
require multiple panels, reconstruction targets
match plotted values, and answerability
verification pairs behave as intended.

Table~\ref{tab:supp_audit} reports the
results. An example is jointly flagged
when both judges reject the same validity
criterion. Because some judgments are missing
or unparseable, the denominators include only
examples with usable judgments from both models.
These automated flags indicate potential
validity issues rather than confirmed errors.

\begin{table*}[t]
\centering
\small
\setlength{\tabcolsep}{5pt}
\begin{tabular}{@{}llrr@{}}
\toprule
Task family &
Validity criterion &
Jointly flagged &
Flagged rate (\%) \\
\midrule

Reconstruction &
Reference answer supported &
5/27 & 18.5 \\

Reconstruction &
CSV matches plotted data &
3/27 & 11.1 \\

Summarization &
Summary claims supported &
15/41 & 36.6 \\

Comparison QA &
Reference answer supported &
1/52 & 1.9 \\

Compositional QA &
Reference answer supported &
28/49 & 57.1 \\

Verification &
Reference answer supported &
5/35 & 14.3 \\

Verification &
Panel-removal pair valid &
2/35 & 5.7 \\

Cross-panel QA &
Requires more than one panel &
2/45 & 4.4 \\

All families &
Chart legible &
1/204 & 0.5 \\

\bottomrule
\end{tabular}

\caption{
Automated visual-validity audit of 300 test
units, with 60 sampled per task family.
Two vision-language models independently
assess whether reference answers are
supported by the visible charts and whether
task-specific validity requirements hold.
``Jointly flagged'' indicates that both
judges rejected the criterion for the same
example. Denominators vary because some
model judgments were unavailable or
unparseable. Reported rates represent
automated validity flags, not human-confirmed
annotation-error rates.
}
\label{tab:supp_audit}
\end{table*}

The largest jointly flagged rate concerns
compositional QA reference-answer support
(28/49, 57.1\%). We manually checked all 28
flagged items. In 23, the reference answer
matches the source cells, and the flag reflects
that the required values are not printed in the
figure and can only be estimated from the axes.
Four involve figure defects (truncated or
missing labels, or a legend covering bars), and
one reference answer is wrong because of a
locale-specific number-parsing error in the
source table. The judges rarely flag chart
legibility (1/204) or cross-panel necessity (2/45).

\paragraph{Residual ambiguity and limitations.}
A rule-based check for placeholder or total
rows and for years repeated across labels
flagged 23 of the 5,673 retained test QA
examples. Manual review confirmed 17 (0.3\%)
as ambiguous: 13 whose answer depends on a
total row and 4 whose year range matches more
than one column or period. The remaining 6
were false matches. The 17 items remain in the
current test set; removing them leaves 5,656
examples.

As a sample-level sensitivity check,
excluding jointly flagged examples preserves
the direction of all 33 joint-minus-base
performance differences on the audited sample,
with a median absolute change of 0.8 points.

The automated audit cannot distinguish
confirmed annotation errors from evaluator
mistakes without additional adjudication.
Moreover, the sample-level sensitivity
analysis does not establish the validity
of the full benchmark.

\section{Qualitative Examples and Analysis}
\label{sec:supp_examples}

\begin{figure*}[t]
\centering
\includegraphics[width=\textwidth]{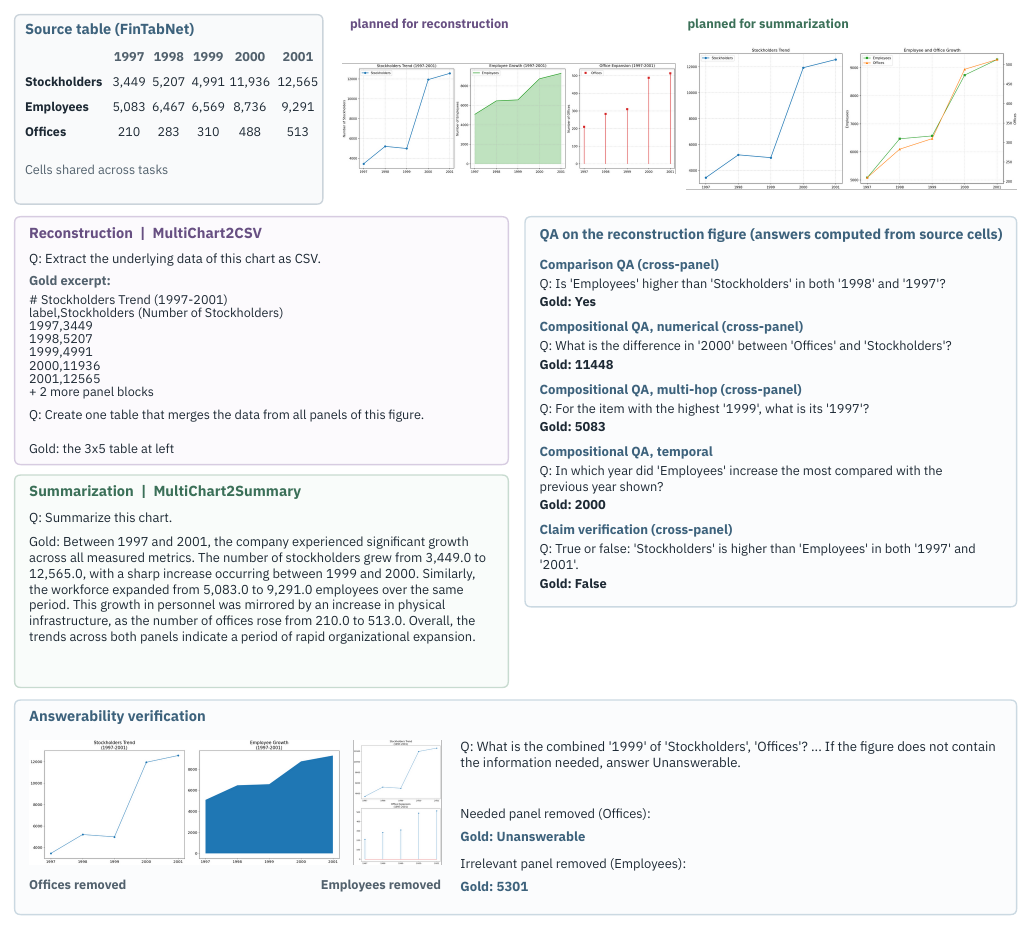}
\caption{
Illustration of the five MultiChartNet task families
using a single FinTabNet source table.
Reconstruction (MultiChart2CSV) and summarization
(MultiChart2Summary) produce different multi-panel
views according to their objectives.
The figure also shows source-grounded QA examples
and an answerability-verification pair in which
removing a required panel changes answerability.
Questions and reference answers are reproduced
from the test set, without the fixed answer-format
instruction.
}
\label{fig:supp_alltask}
\end{figure*}

Figure~\ref{fig:supp_alltask} illustrates how a single
FinTabNet source table supports all five MultiChartNet
task families. The planner generates different multi-panel
views according to the learning objective. For
reconstruction, numerical measures are organized into
separate panels, whereas summarization groups stockholder
information separately from employee and office trends
on a shared time axis. The QA examples use the
reconstruction figure and require evidence from multiple
panels. Answerability verification further evaluates
the effect of removing relevant or irrelevant evidence:
removing the Offices panel makes the question
unanswerable, while removing the Employees panel
preserves its answer.

\paragraph{Source-Grounded Cross-Panel Reasoning}
Table~\ref{tab:supp_grounded_trace} traces the
two cross-panel QA examples in
main-paper Figure~3 from planned views
to their required numerical evidence and
reference answers. The examples illustrate
two reasoning patterns: combining rankings
across panels and using one panel to identify
an entity whose value must be retrieved from
another. Numerical evidence is taken from
the corresponding per-panel reconstruction
targets and checked against the released
QA answers.

\begin{table*}[t]
\centering
\scriptsize
\setlength{\tabcolsep}{4pt}
\renewcommand{\arraystretch}{1.12}
\caption{
Source-grounded reasoning traces for the two
cross-panel QA examples in main-paper Figure~3.
The table identifies the relevant views, numerical
evidence, and reasoning steps required to obtain
each reference answer. Panel values are taken from
the corresponding per-panel reconstruction targets
of the released figures; the full source tables
are not reproduced. Questions and answers are
reproduced from the test set without the fixed
answer-format instruction.
}
\label{tab:supp_grounded_trace}
\begin{tabular}{@{}>{\raggedright\arraybackslash}p{0.11\textwidth}>{\raggedright\arraybackslash}p{0.41\textwidth}>{\raggedright\arraybackslash}p{0.41\textwidth}@{}}
\toprule
 & \textbf{Comparison QA (top in both)} & \textbf{Compositional QA (multi-hop)} \\
\midrule
Source table (dataset ID) & \texttt{wiki\_5224868-3} (WikiTables) & \texttt{pub\_PMC4706617\_4} (PubTables-1M) \\
Planned views & Two panels. Left is a heatmap with parties (CSV, LSAP, DP, Greens) as rows and regions (Centre, Est, Nord, Sud) as columns. Right is a grouped bar chart with regions as rows and ADR, KPL and Other as series. Region names are the shared entity. & Two panels. Left is a bar chart of \texttt{ggt1/Col O} (ratio) for eight protein identifiers. Right is a dual-axis chart of \texttt{\% Cov.} and \texttt{\# Pep} for the same eight identifiers, with \texttt{\# Pep} drawn as the line series. The identifiers are the shared entity. \\
Rendered figure & Released render (two-panel reconstruction), 2,100$\times$900 px. & Released render (two-panel reconstruction), 1,800$\times$900 px. \\
Question and gold & ``Which item ranks in the top two for both `ADR' and `LSAP'?'' Gold \textbf{Est}. & ``For the item with the highest `ggt1/Col O', what is its `\# Pep'?'' Gold \textbf{11}. \\
Source-cell evidence & LSAP row, left panel, by region: Centre 18.9, Est 23.1, Nord 19.1, Sud 33.5, so the top two are Sud 33.5 and Est 23.1. ADR column, right panel, by region: Centre 7.8, Est 11.4, Nord 13.9, Sud 7.1, so the top two are Nord 13.9 and Est 11.4. Only Est is in both. & \texttt{ggt1/Col O}, left panel, is highest for P33157 at 0.63 (next is Q9C5C2 at 0.61). \texttt{\# Pep} for P33157, right panel, is 11. \\
Panels required & Both. The heatmap gives the LSAP ranking and the grouped bars give the ADR ranking, and neither panel alone gives the intersection. Recorded panels needed is 2 of 2. & Both. The left panel selects the item and the right panel supplies its value, so the right panel alone does not say which item to read. Recorded panels needed is 2 of 2. \\
Consistency checks & Recomputing from the reconstruction gold of the same figure returns Est. Rendered figure and panel count (2) match the QA record. The item is in the cleaned test set. & Recomputing from the reconstruction gold of the same figure returns 11. Rendered figure and panel count (2) match the QA record. The item is in the cleaned test set. \\
\bottomrule
\end{tabular}
\end{table*}

\begin{figure*}[t]
\centering
\includegraphics[width=\textwidth]{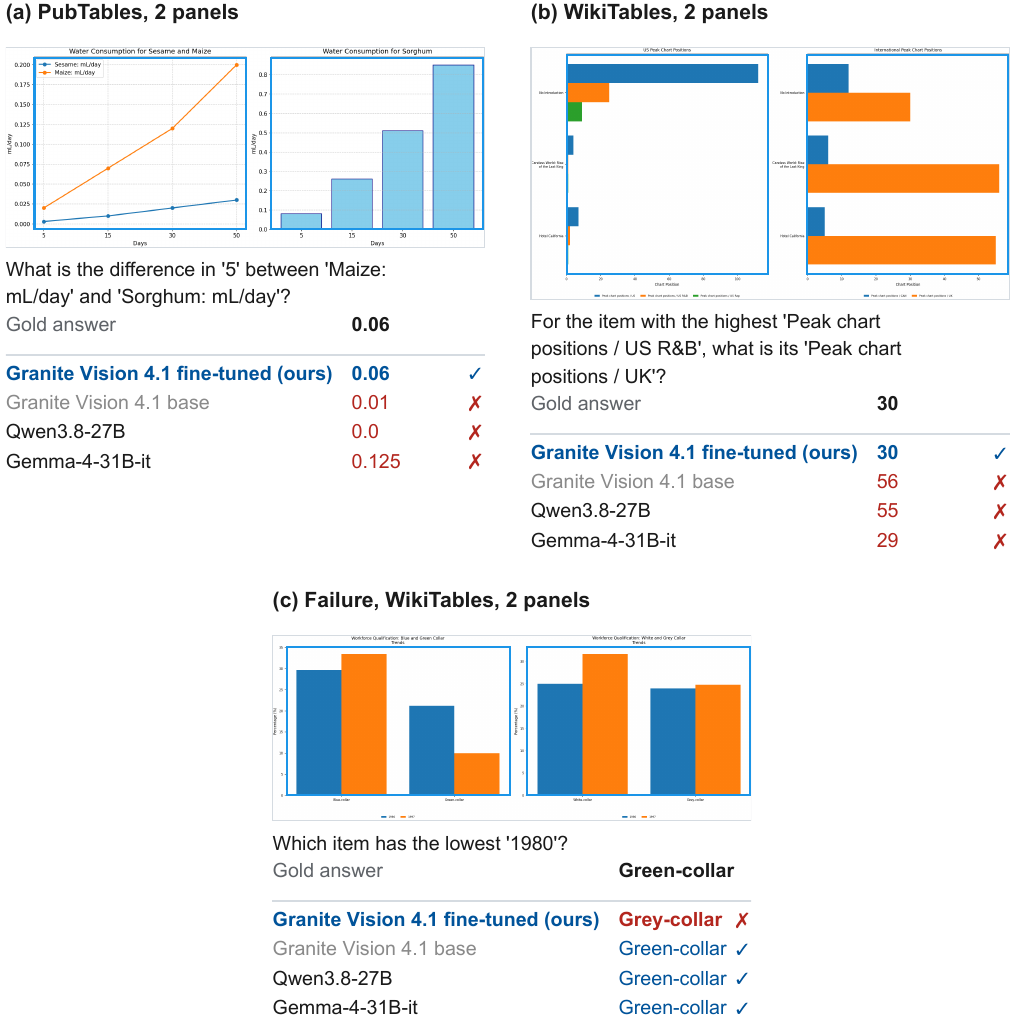}
\caption{
Qualitative successes and failures on cross-panel
QA from the MultiChartNet test set.
Each question requires evidence from two panels,
outlined in blue.
(a, b) Fine-tuned Granite Vision 4.1 correctly
answers questions requiring cross-panel evidence,
while Granite Vision 4.1 base, Qwen3.8-27B,
and Gemma-4-31B-it give incorrect answers.
(c) A failure case in which the fine-tuned model
predicts Grey-collar instead of the reference
answer Green-collar, correctly predicted by
the three reference models.
Responses are reproduced verbatim;
\cmark\ and \xmark\ indicate correctness
under the benchmark scorer.
}
\label{fig:supp_qual}
\end{figure*}

\paragraph{Cross-Panel Reasoning: Successes and Failures}
Figure~\ref{fig:supp_qual} presents representative
success and failure cases from cross-panel QA.
Among the 1,492 cross-panel test questions, both
seeds of jointly fine-tuned Granite Vision 4.1
correctly answer 220 questions missed by both
larger open-weight reference models, while the
reverse occurs for 41 questions.
The figure illustrates two cases from the former
group and one from the latter.

In (a), answering requires comparing maize and
sorghum values from different panels. In (b),
the model must first identify the item with the
highest US R\&B value and then retrieve its UK
value from another panel. The fine-tuned model
answers both questions correctly, while the
reference models shown do not. In contrast,
(c) illustrates a failure case in which the
fine-tuned model selects Grey-collar instead
of the correct Green-collar category.
These examples highlight both successful
cross-panel evidence integration and remaining
reasoning failures.

\paragraph{Challenging cases for frontier VLMs.}
To further illustrate the difficulty of cross-panel
reasoning, we examine predictions from two proprietary
frontier models, Claude Opus 5.5 and GPT-6.2 Sol,
on a selected subset of test questions.
The subset contains 302 test QA items (178 cross-panel
and 124 single-panel) answered correctly
by both seeds of fine-tuned Granite Vision 4.1
but incorrectly by Granite Vision 4.1 base,
Qwen3.8-27B, and Gemma-4-31B-it.
Both frontier models were evaluated using the
same question prompts and chart images, with
temperature set to zero and no additional
system prompt. This analysis is qualitative
and does not constitute a representative
comparison of frontier-model performance.

\begin{figure*}[t]
\centering
\includegraphics[width=\textwidth]{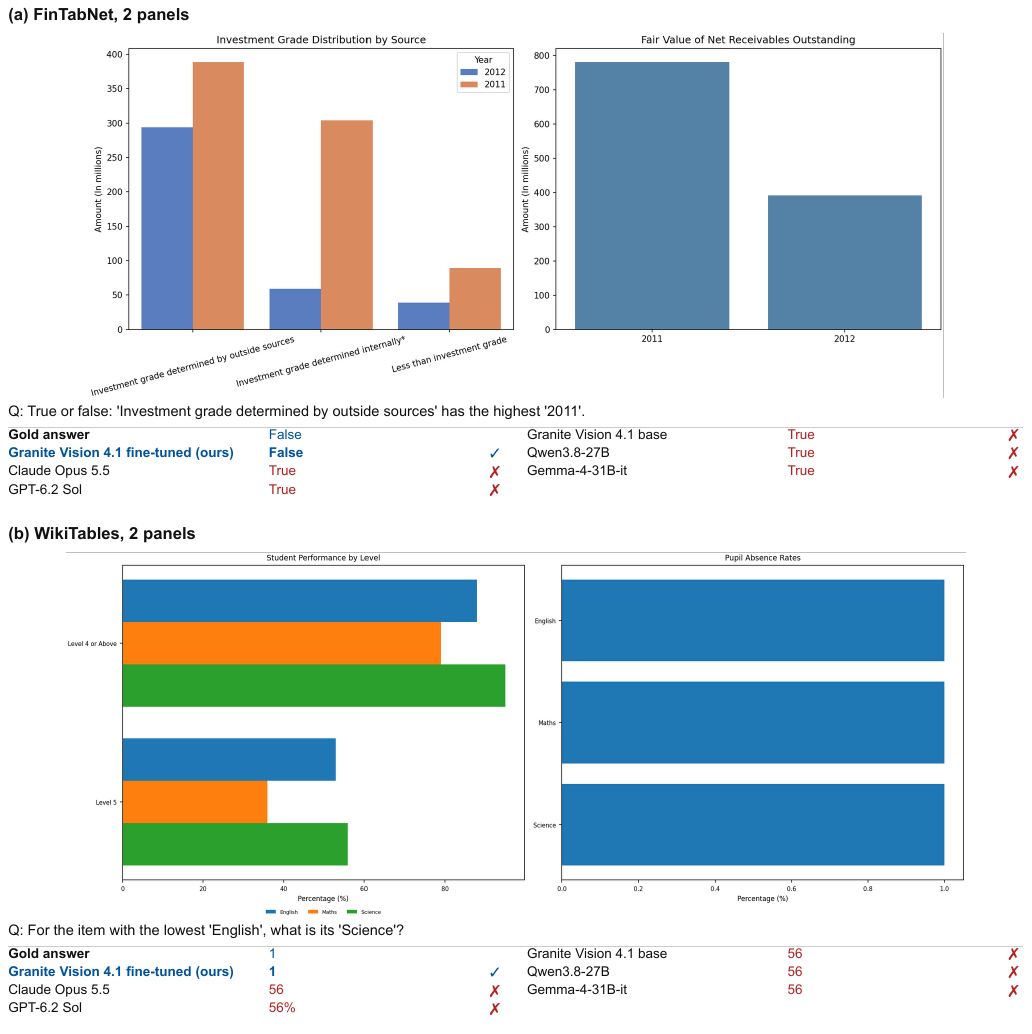}
\caption{
Challenging cross-panel QA examples involving
two proprietary frontier VLMs.
Both examples are answered correctly by
fine-tuned Granite Vision 4.1 but incorrectly
by Claude Opus 5.5 and GPT-6.2 Sol.
(a) Evaluating a maximum-value claim requires
considering both panels.
(b) A two-step question requires identifying
the lowest English percentage across panels
before retrieving the corresponding Science
value.
The examples were selected after manual inspection
of shared frontier-model failures on a
non-representative subset of 302 questions where
the fine-tuned model succeeded and the open-weight
reference models failed.
Responses are reproduced verbatim;
\cmark\ and \xmark\ indicate correctness
under the benchmark scorer.
}
\label{fig:supp_frontier}
\end{figure*}

Claude Opus 5.5 and GPT-6.2 Sol fail on 30 and
45 of these 302 questions, respectively,
including 23 shared failures. Manual inspection
of the shared failures identified four cases
in which the rendered figures unambiguously
support the reference answers.
Figure~\ref{fig:supp_frontier} presents two
of these cases, selected for their consistent
units and scales across panels.

In (a), evaluating the claim about the highest
2011 value requires inspecting both panels,
as the maximum appears in the right panel.
In (b), identifying the lowest English
percentage requires examining the right
panel before retrieving the corresponding
Science value. The incorrect responses are
consistent with overlooking relevant evidence
outside a single panel.
These examples illustrate that even capable
VLMs can struggle to integrate distributed
visual evidence in multi-panel charts.

\section{Additional Experimental Results}
\label{sec:supp_results}

\subsection{Training and Evaluation Setup}

\paragraph{Models and training.}
We fine-tune Granite Vision 4.1, Qwen3.5-4B,
and LLaVA-1.6-7B using the LoRA training
configuration described in the main paper.
Joint runs freeze the vision tower, while
Granite Vision 4.1 and LLaVA-1.6-7B task
specialists additionally train a vision-tower
adapter. The reported Qwen3.5-4B joint model
additionally uses a KL-regularized adapter,
added post hoc and selected through
development validation. All reported joint
results average two training seeds.

\paragraph{Data mixtures.}
The joint training files contain 1,037,835
Granite Vision 4.1, 1,026,190 Qwen3.5-4B,
and 937,617 LLaVA-1.6-7B examples.
A shared core of 793,295 examples includes
665,372 MultiChartNet examples and 127,923
general chart and replay examples. 
Additional family-specific self-distillation
examples account for the differences in
training-set sizes.

\paragraph{Evaluation protocol.}
We use deterministic decoding with task-specific
output limits and fixed answer-format instructions.
All models receive the same task prompts and
images. Outputs are normalized according to
the scoring rules below.
Qwen3.5-4B is evaluated with thinking disabled.
Reported results use task-specific output limits.
As a check, items truncated for any compared
model were rerun for all compared models with
a 16,384-token output limit.

\paragraph{Scoring rules.}
Each metric averages per-item scores between 0 and 1,
reported in percent. Missing or empty outputs score 0,
except where summary precision is undefined.
Only RMS-F1 follows a published implementation
(DePlot~\cite{liu2023deplot}); the remaining metrics
use our fixed task-specific scorers.
Confidence intervals use table-clustered bootstrap
resampling~\cite{efron1993bootstrap}, with Holm
adjustment~\cite{holm1979} for multiple comparisons.

\noindent\textbf{Reconstruction.}
Numerical reconstruction scores parse at most one number
per field from CSV, markdown, or whitespace-separated
tables, handling currency and percent signs, thousands
separators, and parenthesized negatives while ignoring
labels. The same parser is applied to predictions and
references. Numbers are matched one-to-one in output
order within 1\% relative tolerance (0.01 for reference
magnitudes below 1). Per-panel and merged-table F1
are computed from the matched, predicted, and reference
counts. RMS-F1 follows DePlot~\cite{liu2023deplot},
matching cells by header similarity with default
thresholds of 0.5 for text and 0.1 for relative numeric
error, and taking the better score between the predicted
table and its transpose. Exact-position F1 requires
matching normalized row headers, column headers,
and cell values without numerical tolerance.

\noindent\textbf{Summarization.}
Summary precision measures the share of generated numbers
matching source-table cells or plotted values within 1\%;
coverage measures the share of reference-summary numbers
recovered within the same tolerance. Years, quoted labels,
ordinals, and structural identifiers (e.g., panel or row
numbers) are excluded, while magnitude words such as
million and billion are accounted for. Precision is
undefined for outputs without scorable numbers and
excluded from the mean. Paired comparisons use the
intersection of items with finite scores, so their
differences may not equal differences of marginal means.

\noindent\textbf{QA.}
Responses are parsed after the Answer marker.
Numeric answers match when any predicted number is
within 1\% of the reference (minimum tolerance 0.005).
The scorer compares both signed and absolute
values, so sign errors on signed differences
are not penalized. Year answers must match the first predicted year;
Boolean answers must match the first response word.
Other answers use normalized substring matching.

\noindent\textbf{Verification.}
A response abstains only when its normalized answer
equals ``Unanswerable''. Verification accuracy measures
QA correctness after removing an irrelevant panel
(abstention scores 0), while false abstention measures
the fraction of pairs that unnecessarily abstain.
Pair success requires abstention when a needed panel
is removed and a correct answer when an irrelevant
panel is removed, except for corrected answerable
items, which require a correct non-abstaining answer
in both conditions.

\paragraph{Statistical analysis.}
Joint results average two training seeds.
Test-set confidence intervals use paired 95\%
bootstrap resampling clustered by source
table~\cite{efron1993bootstrap}, while
public-benchmark intervals use paired
item-level resampling. Statistical comparisons
against larger reference models use Holm
correction~\cite{holm1979}. Of the 22
comparisons between the Granite Vision 4.1
joint model and two larger reference models,
21 remain significant after correction
($p < 0.05$).

\subsection{Additional Benchmark Results}

\paragraph{Structure-aware reconstruction.}
Numeric-only F1 measures value recovery but does not establish correct panel structure. For example, the reported Qwen3.5-4B joint model achieves 73.77 per-panel numeric F1 but only 19.04 per-panel RMS-F1 and 0.0\% panel-count match. Merged-table RMS-F1 therefore provides an important complementary measure when models do not reproduce the target panel segmentation. Table~\ref{tab:supp_rms12} reports the structure-aware results for all three fine-tuned model families and the larger references.

\begin{table*}[t]
\centering\scriptsize\setlength{\tabcolsep}{4pt}
\caption{Structure-aware reconstruction on MultiChartNet test (8,192-token evaluation; 1,344 items per reconstruction task). Numeric F1 and RMS-F1 are reported for the base and joint models; $\Delta$ denotes joint minus base with paired 95\% source-table-clustered intervals. Panel match is the proportion of predictions with the correct panel count. Per-panel RMS-F1 penalizes panel-count mismatches, making merged-table RMS-F1 particularly informative for models with low panel match. The first Qwen3.5-4B joint merge, before the KL-regularized adapter, is included for context.}\label{tab:supp_rms12}
\begin{tabular}{llrrrrrr}
\toprule
Model & Task & Num.\ F1 base & Num.\ F1 joint & RMS-F1 base & RMS-F1 joint & RMS-F1 $\Delta$ & Panel match (joint) \\
\midrule
Granite Vision 4.1 & Per-panel & 72.92 & 87.26 & 25.36 & 83.28 & +57.92 [+56.18, +59.65] & 99.0\% \\
 & Merged & 60.36 & 83.53 & 45.03 & 79.02 & +33.98 [+31.98, +36.10] & \\
Qwen3.5-4B (reported joint) & Per-panel & 59.36 & 73.77 & 13.44 & 19.04 & +5.60 [+4.98, +6.14] & 0.0\% \\
 & Merged & 60.34 & 77.66 & 42.94 & 64.33 & +21.39 [+19.13, +23.78] & \\
Qwen3.5-4B (first joint) & Per-panel & 59.36 & 74.82 & 13.44 & 19.48 & +6.03 [+5.43, +6.60] & $<$0.1\% \\
 & Merged & 60.34 & 78.06 & 42.94 & 64.41 & +21.47 [+19.11, +23.78] & \\
LLaVA-1.6-7B & Per-panel & 3.00 & 39.14 & 0.36 & 39.48 & +39.11 [+37.11, +41.34] & 89.6\% \\
 & Merged & 4.78 & 33.24 & 1.39 & 32.43 & +31.04 [+28.91, +33.11] & \\
\midrule
Qwen3.8-27B & Per-panel / Merged & \multicolumn{2}{c}{68.71 / 71.37} & \multicolumn{2}{c}{17.76 / 60.47} & & 3.9\% \\
Gemma-4-31B-it & Per-panel / Merged & \multicolumn{2}{c}{48.27 / 51.06} & \multicolumn{2}{c}{20.63 / 44.48} & & 22.1\% \\
\bottomrule
\end{tabular}
\end{table*}

\paragraph{Public benchmark protocol.}
We compare joint models with their base models without additional benchmark-specific fine-tuning. We distinguish development benchmarks (ChartQA, the ChartQAPro standard first-turn proxy, and MultiChartQA) from held-out evaluations (official ChartQAPro, CharXiv, PlotQA, ChartBench, and InterChart). We use the respective official evaluation procedures where available: official ChartQAPro scoring, the full-response CharXiv judge, PlotQA relaxed accuracy, ChartBench's official-code scorer, and the InterChart rule diagnostic. MultiChartQA uses a fixed Gemma-4-31B-it judge that allows fractional credit. Qwen3.5-4B results use thinking disabled and should be interpreted within that decoding setting.

\paragraph{Robustness to rendering style.}
We sample 1,000 test-set questions (354 cross-panel and 646 single-panel) over 478 figures and re-render each figure from its gold per-panel tables. The first condition uses five matplotlib themes absent from training, varying palettes, fonts, layouts, and, where appropriate, chart types; the second uses Plotly. An automatic read-back check confirms that titles, labels, series, and values match the source tables, preserving the reference answers. Models answer the same questions on the original and re-rendered figures, with paired 95\% bootstrap intervals clustered by figure.

Table~\ref{tab:supp_style} shows that all three joint models retain gains over their base models across both rendering conditions, although the size of the gains changes. Unseen matplotlib themes reduce accuracy for most models, while Plotly generally improves it. Granite Vision 4.1 joint's lead over Qwen3.8-27B on the original figures (+9.8 points) is not statistically distinguishable from zero on either re-rendered condition (+0.6 with themes; +1.5 with Plotly). These controlled style changes do not establish generalization to additional naturally occurring multi-panel figures.

\begin{table*}[!t]
\centering\scriptsize\setlength{\tabcolsep}{4pt}
\caption{Rendering-style robustness on 1,000 MultiChartNet test questions (\%). Original denotes released figures; Themes denotes five unseen matplotlib styles; Plotly denotes re-rendered figures. Joint results average two seeds; differences are joint minus base with paired 95\% confidence intervals clustered by figure.}\label{tab:supp_style}
\begin{tabular}{@{}llrrrrrr@{}}
\toprule
& & \multicolumn{3}{c}{Accuracy} & \multicolumn{3}{c}{Joint minus base} \\
\cmidrule(lr){3-5}\cmidrule(l){6-8}
Family & Model & Original & Themes & Plotly & Original & Themes & Plotly \\
\midrule
Granite Vision 4.1 & Base & 65.4 & 60.0 & 71.9 & \multirow{2}{*}{+14.2 [+11.6, +17.0]} & \multirow{2}{*}{+9.9 [+7.3, +12.6]} & \multirow{2}{*}{+13.0 [+10.6, +15.4]} \\
 & Joint & 79.7 & 70.0 & 84.9 & & & \\
\addlinespace[2pt]
Qwen3.5-4B & Base & 57.9 & 54.2 & 69.7 & \multirow{2}{*}{+20.0 [+17.3, +22.7]} & \multirow{2}{*}{+15.0 [+12.1, +17.8]} & \multirow{2}{*}{+17.5 [+14.8, +20.4]} \\
 & Joint (reported) & 77.9 & 69.2 & 87.2 & & & \\
\addlinespace[2pt]
LLaVA-1.6-7B & Base & 26.6 & 28.8 & 30.3 & \multirow{2}{*}{+17.1 [+14.1, +20.5]} & \multirow{2}{*}{+12.0 [+8.8, +15.3]} & \multirow{2}{*}{+20.6 [+17.3, +24.0]} \\
 & Joint & 43.8 & 40.8 & 50.9 & & & \\
\addlinespace[2pt]
Reference & Qwen3.8-27B & 69.8 & 69.4 & 83.4 & \multicolumn{3}{c}{Granite joint minus Qwen3.8-27B} \\
 & & & & & +9.8 [+7.2, +12.5] & +0.6 [$-$2.2, +3.2] & +1.5 [$-$0.8, +3.9] \\
\bottomrule
\end{tabular}
\end{table*}

\subsection{Ablation Studies}

\paragraph{Generic tiled-chart control.}
This control tests whether generic multi-panel supervision can reproduce the benefits of MultiChartNet. Starting from the Granite Vision 4.1 joint training mixture, we replace its 665,372 MultiChartNet rows with the same number of examples consisting of unrelated ChartNet charts arranged in tiles, while retaining the other 372,463 rows and the training recipe. The tiled control uses per-chart CSV targets only; thus, per-panel reconstruction is the task-matched comparison, while the remaining metrics assess transfer from generic multi-panel CSV supervision. Because the control changes both panel coordination and the supervision mixture, it does not isolate semantic planning alone.

Table~\ref{tab:supp_tiledctl} shows that MultiChartNet substantially outperforms the tiled control on per-panel reconstruction, cross-panel compositional QA, and verification pair success. Although the tiled control has lower false abstention, it often fails to abstain when required evidence is removed, reducing its pair success. The principal advantages persist across two training seeds.

\begin{table*}[t]
\centering\scriptsize\setlength{\tabcolsep}{4pt}
\caption{Generic tiled-chart control for Granite Vision 4.1 (seed 1; 8,192-token evaluation). The control replaces MultiChartNet training rows with equal-count tiled ChartNet examples using CSV-only supervision; all other rows and the training configuration are retained. Differences are percentage points with paired 95\% source-table-clustered intervals. Lower false abstention is better; summary-precision denominators differ slightly from the main table.}\label{tab:supp_tiledctl}
\begin{tabular}{lrrrrr}
\toprule
Metric & Base & Tiled control & MultiChartNet & Control $-$ base & MultiChartNet $-$ control \\
\midrule
Per-panel F1 & 72.92 & 72.16 & 87.33 & $-$0.76 [$-$1.58, +0.08] & +15.17 [+13.94, +16.45] \\
Merged-table F1 & 60.36 & 36.85 & 83.61 & $-$23.51 [$-$25.68, $-$21.38] & +46.76 [+44.59, +49.03] \\
Summary precision & 70.37 & 68.84 & 86.52 & $-$1.52 [$-$2.79, $-$0.18] & +17.70 [+15.96, +19.49] \\
Summary coverage & 69.05 & 67.04 & 68.21 & $-$2.01 [$-$3.62, $-$0.37] & +1.17 [$-$1.21, +3.53] \\
Comparison cross-panel QA & 63.73 & 65.93 & 82.71 & +2.20 [0.00, +4.46] & +16.78 [+13.20, +20.51] \\
Comparison single-panel QA & 86.13 & 86.40 & 91.35 & +0.27 [$-$1.25, +1.86] & +4.95 [+2.51, +7.29] \\
Compositional cross-panel QA & 31.49 & 32.04 & 58.20 & +0.55 [$-$1.12, +2.16] & +26.16 [+22.55, +30.11] \\
Compositional single-panel QA & 52.41 & 51.97 & 66.93 & $-$0.44 [$-$2.02, +1.12] & +14.96 [+12.15, +17.59] \\
Verification accuracy & 64.52 & 70.75 & 64.73 & +6.24 [+3.49, +9.11] & $-$6.02 [$-$10.43, $-$1.69] \\
Verification pair success & 39.57 & 30.75 & 61.94 & $-$8.82 [$-$12.68, $-$4.97] & +31.18 [+25.11, +36.84] \\
False abstention$\downarrow$ & 14.41 & 5.16 & 20.00 & $-$9.25 [$-$12.13, $-$6.78] & +14.84 [+11.28, +18.68] \\
\bottomrule
\end{tabular}
\end{table*}

\paragraph{Question-family-aware view planning.}
We compare the released semantic planner (A), a question-family-aware variant (Q), and heuristic splitting (H) using Granite Vision 4.1 on comparison and multi-hop reasoning. The released planner is conditioned on the broad learning objective but not on the individual QA family; the Q variant additionally conditions view selection on the question family. Thus, ``task-agnostic'' in Table~\ref{tab:planner} means \emph{question-family-agnostic}, not agnostic to reconstruction versus summarization. The comparison fixes the source-table pool and candidate-question bank, matches training-row counts, and uses the same renderer, quality gates, model, and training recipe. Five paired seeds are evaluated on 2,016 fixed questions.

\begin{table}[t]
\centering\scriptsize\setlength{\tabcolsep}{3pt}
\caption{View-planning ablation on Granite Vision 4.1 (QA accuracy, \%). End-to-end arms train on their own answerable questions (five paired seeds); intersection arms train only on questions answerable under every planner (two seeds). Tables gives the figure units (source table and figure) behind the comparison / multi-hop training rows, as a mean over seeds, and Yield the share of candidate questions that were answerable under each planner's views. Row counts are matched across arms.}\label{tab:planner}
\begin{tabular}{@{}lrrrrr@{}}
\toprule
Planner & Comp. & Multi-hop & Mean & Tables & Yield (\%) \\
\midrule
\multicolumn{6}{@{}l}{\textit{End-to-end}} \\
\quad Task-agnostic, released (A) & 89.4 & 43.4 & 66.4 & 4,866/6,924 & 34.3/68.3 \\
\quad Question-aware (Q) & 89.3 & {48.8} & {69.0} & 2,111/3,057 & 7.2/13.2 \\
\quad Heuristic split (H) & 89.6 & 48.1 & 68.8 & 5,906/7,536 & 36.8/68.4 \\
\midrule
\multicolumn{6}{@{}l}{\textit{Controlled intersection}} \\
\quad Task-agnostic, released (A) & 88.5 & 47.6 & 68.1 & -- & -- \\
\quad Question-aware (Q) & {88.8} & 46.8 & 67.8 & -- & -- \\
\quad Heuristic split (H) & 88.2 & 48.9 & 68.6 & -- & -- \\
\bottomrule
\end{tabular}
\end{table}

Question-family-aware planning improves the equally weighted comparison/multi-hop average over the released planner by +2.64 points (Holm-adjusted 97.5\% interval [+1.44, +3.84]), concentrated in multi-hop reasoning (+5.34 points). On 166 held-out questions evaluated through view procedures not used by the training planners, the advantage is +4.18 points (95\% interval [+0.61, +8.07]). However, restricting training to questions answerable under every planner removes the detectable Q--A advantage ($-$0.25 points; 95\% interval [$-$1.08, +0.59]). This is consistent with an effect of which supervision becomes answerable, but does not isolate its mechanism: answerable yield and source-table coverage differ despite matched training-row counts. The primary Q--H comparison is also inconclusive (+0.22 points; interval includes zero).

\paragraph{Training-data scale.}
We train Granite Vision 4.1 (seed 1) with nested 10\%, 25\%, 50\%, and 100\% subsets of the joint training mixture, stratified by source bucket and preserving verification pairs. Each subset uses the same one-epoch training recipe, so increasing data also increases the number of optimization steps. As shown in main-paper Figure~5a, nine of eleven test metrics improve monotonically with scale. At 50\% of the data, per-panel reconstruction F1 reaches 86.23 versus 87.33 at full scale (a gap of 1.10 [0.56, 1.63]), while cross-panel compositional QA increases from 52.99 to 58.20 (a gap of 5.21 [2.97, 7.49]). Verification accuracy and false abstention are non-monotonic, so the results do not imply uniform gains on every metric.

\end{document}